\documentclass[11pt,a4paper]{article}

\usepackage[left=2.45cm,right=2.45cm,top=2.25cm,bottom=2.25cm]{geometry}
\usepackage[T1]{fontenc}
\usepackage{lmodern}
\usepackage{amsmath,amssymb,amsthm}
\usepackage{graphicx}
\usepackage{booktabs}
\usepackage{subcaption}
\usepackage{caption}
\usepackage[round]{natbib}
\usepackage{microtype}
\usepackage[hidelinks]{hyperref}
\usepackage{xcolor}

\graphicspath{{figures/}}
\newcommand{\ICdefl}{\mathrm{IC}_{\mathrm{defl}}}
\newcommand{\Neff}{N_{\mathrm{eff}}}
\newcommand{\Ntr}{N_{\mathrm{tr}}}

\title{Grounding Beats Evolution: An Ablation Study of\\
Literature-Grounded LLM Agents\\
for Alpha Factor Research}

\author{%
Luca W\"urker\\[4pt]
{\normalsize Department of Mathematics, Imperial College London}\\[1pt]
{\normalsize\texttt{luca.wuerker@gmail.com}}%
}

\date{August 2026}

\begin{document}
\maketitle

\begin{abstract}
Alpha factors are the predictive market signals at the
core of systematic investing. Their discovery is often automated today by
evolutionary search over candidate formulas, and the newest systems place
large language models inside that loop as mutation and recombination
operators. In this paper, we present a complete agentic alpha-research system built in this tradition and then measured which of its parts actually earn their
place. In this system, agents ground their hypotheses in a corpus of 1{,}723 research papers
organised as a knowledge graph whose queries point them at documented but
still unexploited economic mechanisms; every candidate becomes executable
code, is scored by a deterministic multi-objective evaluator, and counts
toward a multiple-testing correction, and the decisive evidence is a
five-year walk-forward record in which each half-year block is scored before
the system may adapt to it. An ablation of nine configurations against a
genetic-programming baseline and a published collection of 101 formulaic
alphas then inverts the field's emphasis. A state-of-the-art model prompted
on its own produces a collection whose record is no better than what a
search over as many candidates without any predictive content would have
found by chance. The component that carries the performance is not the
evolutionary loop but the grounding of ideas in the literature, which
matches the quality of the full system at roughly an eighth of its cost, and
an adversarial review stage adds no value. The grounded collections
rival the published benchmark in combined predictive power while being
several times less internally redundant, and this combination survives
replication across seeds and transfer to a second, never-seen market. The
scarce resource in automated alpha research turns out to be well-directed
ideas rather than search intensity. All reported quantities are forecast
statistics, no return claims are made, and the training-data contamination
channel is bounded rather than closed. The framework, the knowledge-graph
snapshot and every run configuration are open source at
\url{https://github.com/lucawuerker/alpha-factor-agents}.
\end{abstract}

\vspace{0.4em}

\vspace{0.4em}

\section{Introduction}\label{sec:intro}

In traditional quantitative equity research, a researcher reads the literature, forms an economic
hypothesis, implements it as a signal over market data, and tests whether
the signal predicted returns.\footnote{Much of industry practice has shifted
toward purely data-driven pipelines that mine large feature spaces with no specific
economic hypothesis behind each signal. This paper deliberately studies the
hypothesis-driven form, for a reason its results bear out: search without an
economic prior is exactly the setting in which overfitting to historical
data is hardest to control, and one of our baselines illustrates the
failure mode directly.} A rule of this kind is called an alpha factor, or
simply an alpha; throughout the paper the term means such a predictive
signal, not a priced risk factor in the asset-pricing sense. For two
decades the implementation-and-test
half of this activity has been automated by evolutionary search over
formula spaces \citep{koza1994genetic,zhang2020autoalpha,yu2023generating},
and the arrival of large language models extended the same template rather
than replacing it. FunSearch and AlphaEvolve use an LLM as the mutation
operator of an evolutionary loop over programs for mathematical discoveries
\citep{romera2024mathematical,novikov2025alphaevolve}, and the
finance-specific systems that followed, from Alpha-GPT through AlphaAgent to
R\&D-Agent(Q), keep a closed loop of proposal, evaluation and feedback at
the centre of their designs
\citep{wang2025alpha,tang2025alphaagent,wang2026factorminer,yu2026alphamemo,li2026r}.
The field's collective bet is that search intensity converts into research
output.

This paper reports a controlled test of that bet. We built a full agentic
alpha-research system in the evolutionary tradition, constructed so
that each component can be switched off independently. Ideation is grounded
in a corpus of 1{,}723 papers organised as a knowledge graph whose queries
return documented economic mechanisms that no alpha in the current
collection exploits. Hypotheses become executable alpha programs, a
deterministic evaluator scores every candidate on four objectives including
its marginal contribution to the combined forecast, a multi-objective
selection layer over a structured population governs survival, and LLM
mutation and crossover operators close the loop. A system that tests many candidates on the same history will find some that
look good by luck alone, and the more it tests, the better its best accident
looks. The framework therefore counts every candidate it evaluates, and
every reported record carries a deflated counterpart that subtracts what a
search of that size would have found by chance. The decisive evidence for
every configuration is a prequential walk-forward record over five years of
data, in which each half-year block is scored before any part of the search
may adapt to it. The protocol is designed against the recent argument that results reported
by LLM trading systems should not be taken at face value
\citep{ye2026alpha}. That critique demands that the model never grades its
own proposals, that every examined candidate is counted, that no evaluation
window is reused, and that the contamination of the model's training corpus
with the evaluation period is at least bounded, and the framework of
Section~\ref{sec:framework} meets each demand by construction.

Run as an ablation ladder of nine arms against a genetic-programming
baseline and the published 101 formulaic alphas
\citep{kakushadze2016formulaic}, the system locates its own value in a place
its design did not anticipate and we report the following three main findings. First, a
state-of-the-art model prompted to invent alphas on its own is not
competitive; its record is statistically indistinguishable from selected
noise, and this replicates across seeds. Second, the evolutionary loop adds
little once ideation is grounded. Twenty generations of LLM mutation and
crossover move the deployable record only slightly while spending
ten times the trial count and seven times the dollars, and grounded one-shot
ideation therefore dominates once the deflation its smaller search earns is
priced in. Adversarial review, a debate stage between hypothesis and
implementation, makes records worse wherever it is enabled. Third, what the
grounded configurations produce is not individually stronger alphas than
the published benchmark but far less redundant collections. Under the sparse
linear combiner that constitutes the deployable record, collections of
twenty-odd alphas produced autonomously for about fifteen dollars match the
101 alphas while carrying five to seven times their effective-alpha share.
They replicate across seeds, and they transfer unchanged to a second market.

The message we draw for the field is that the scarce resource in agentic
alpha research is well-directed ideas rather than search intensity. The
map of the literature, and the operators that turn distant regions of that
map into coherent new hypotheses, are where investment should go; more
generations of evolution are not. Section~\ref{sec:related} places this claim in the
literature, Sections~\ref{sec:framework} and~\ref{sec:design} specify the
system and the experiment, Section~\ref{sec:results} reports the evidence,
and Section~\ref{sec:discussion} develops the implications.

\section{Related work}\label{sec:related}

\paragraph{Evolutionary alpha mining.} Representing alphas as formulas
makes discovery a search problem, and genetic programming is its classical
solver \citep{koza1994genetic}. AutoAlpha diagnoses the failure modes that
recur throughout this literature - sparse rewards in a vast space, collapse
onto local formula families, and premature convergence - and answers them
with hierarchical search and diversity preservation
\citep{zhang2020autoalpha}. AlphaGen shifts the objective from standalone
strength to the performance of the combined collection
\citep{yu2023generating}, a principle our evaluator adopts. These systems
search a fixed operator grammar and do not read, hypothesise or explain. This is exactly the missing layer our architecture supplies.

\paragraph{LLM-driven search and agentic systems.} FunSearch demonstrated
that an LLM proposing programs inside an evaluate-and-select loop can make
genuine discoveries, and AlphaEvolve scaled the pattern to multi-objective
evaluators and structured populations
\citep{romera2024mathematical,novikov2025alphaevolve}. In finance,
Alpha-GPT uses an LLM as a human-steerable front end to a conventional
mining layer \citep{wang2025alpha}; AlphaAgent adds structural originality
and complexity control against crowded and over-engineered formulas
\citep{tang2025alphaagent}; FactorMiner and AlphaMemo accumulate memory over
the system's own trials \citep{wang2026factorminer,yu2026alphamemo}; and
R\&D-Agent(Q) automates the full research-and-development cycle with a
bandit alternating between factor and model improvements \citep{li2026r}.
Across all of these, external written knowledge enters weakly or not at
all. Hypotheses come from the model's parameters, expert prompts, or the
system's own history, and none of these ground generation in a structural map of
what the literature documents. Reported evidence, moreover, is typically a
backtest return with no accounting of the number of candidates examined along the way.

\paragraph{Evidence standards.} The statistics of automated search are well
understood. Selection inflates the best observed statistic, so the burden of
proof must grow with the number of trials
\citep{harvey2016and,bailey2014deflated}, and adaptive reuse of an
evaluation sample invalidates naive holdouts \citep{dwork2015reusable}. Ye
et al.\ argue that LLM-based trading systems add failure modes of their own,
above all temporal contamination through training corpora that contain the
evaluation period, and propose that language models serve as auditable
components upstream of deterministic evaluation rather than as the final
authority \citep{ye2026alpha}. Reported returns of published agents drop sharply once evaluation crosses the training cutoff
\citep{li2025profit}, and independent runs against one base model produce
heavily overlapping factor exposures \citep{kinlay2026agent}. Our protocol
adopts this critique as a design constraint, and we report forecast
statistics only.

\paragraph{Knowledge graphs and literature-based discovery.} Flat
retrieval-augmented generation \citep{lewis2020retrieval} answers
similarity queries, but a research agenda requires coverage queries - which
effects are well documented and which of them are under-exploited by the current collection. GraphRAG organises a corpus into an entity graph with
community summaries to support exactly such corpus-level questions
\citep{edge2024local,hogan2021knowledge}. The idea that structural views of the
literature can generate hypotheses predates language models. Swanson
derived a clinically confirmed hypothesis by connecting two bodies of
medical literature that no single paper joined
\citep{swanson1986undiscovered}, and this literature-based-discovery
tradition motivates both our gap queries and the outlook of
Section~\ref{sec:discussion}. To our knowledge no published alpha-discovery
system grounds its hypothesis generation in such a map, which is the gap
this work fills and, as it turns out, the component that carries the value.

\section{The framework}\label{sec:framework}

This section compresses the system to what the ablation requires; the
complete specification, including all prompt templates, validation rules and
hyperparameters, is in the public repository \citep{wuerker2026repo}, which
also contains the full text of the underlying MSc thesis.

\begin{figure}[t]
\centering
\includegraphics[width=0.98\textwidth]{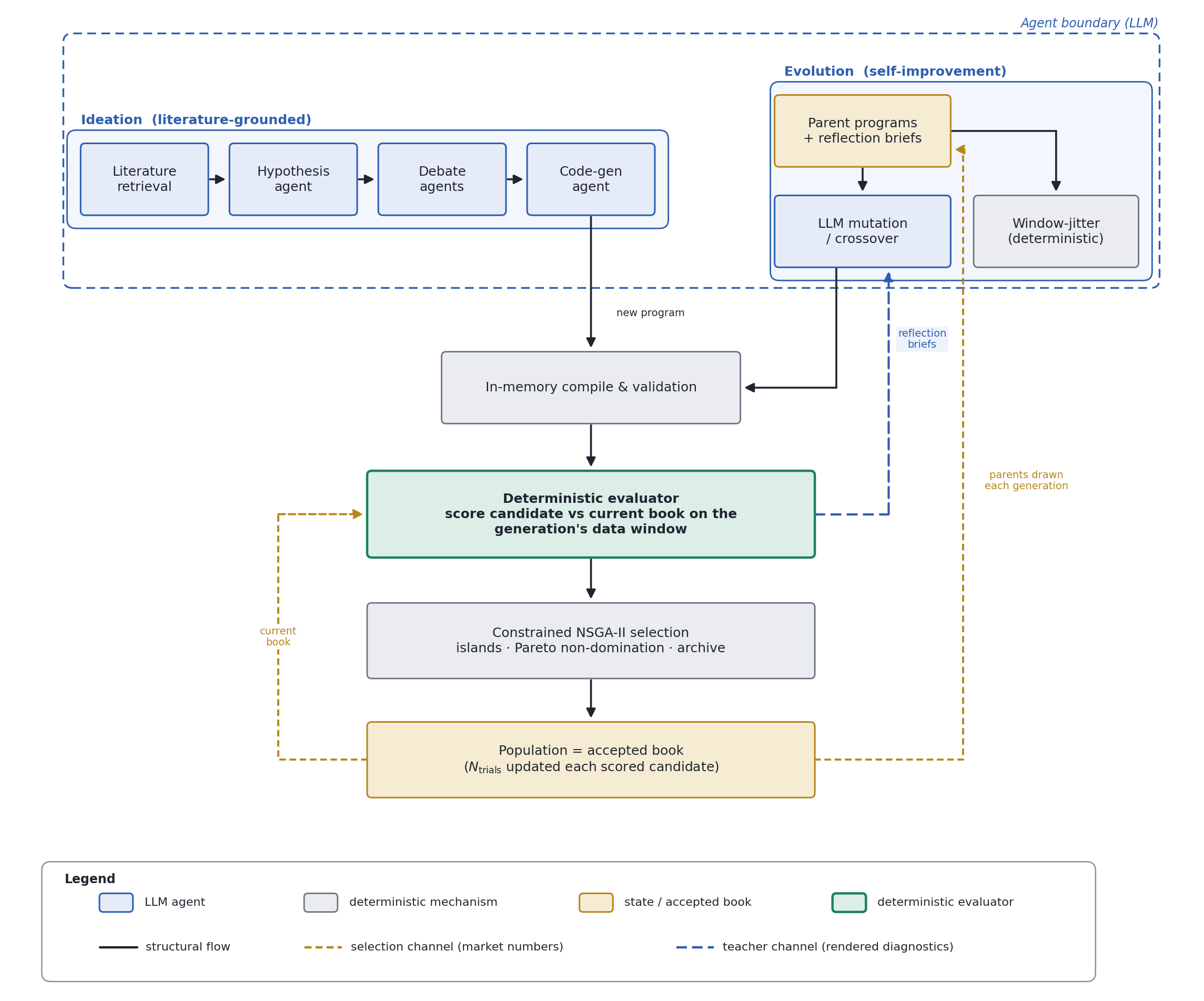}
\caption{The research loop. Ideation (left) grounds hypotheses in the
literature via the knowledge graph and passes them through optional review
and code generation; evolution (right) mutates and recombines existing
parents guided by deterministic reflection briefs. Both channels meet in the
same validation, the same deterministic evaluator and the same selection
layer. Dashed lines mark the two feedback channels, selection consuming only
the objective vector and the teacher channel carrying rendered diagnostics.}
\label{fig:loop}
\end{figure}

\subsection{Data and prediction task}\label{sec:data}

All experiments run on daily bars of the Nasdaq-100 universe from January
2010 to July 2026, reconstructed point-in-time from the historical
constituent record of the data vendor, Financial Modeling Prep, so that
each of the 232 names that ever belonged to the
index contributes data exactly during its membership. The panel spans
4{,}165 trading days at a fill density of $0.42$. Agents observe 55 data
fields spanning across daily market data, quarterly fundamentals stamped at filing dates,
analyst estimates and earnings surprises stamped at report dates, so the
value of any field at date $t$ was publicly known at $t$. The prediction
task is fixed across every configuration. An alpha maps the panel to a
signal panel $(x_{t,a})$, and its quality is the pooled information
coefficient (IC) \citep{grinold2000active} at the fixed horizon of $h=6$
trading days,
\begin{equation}
\mathrm{IC}_h(X)
=
\frac{\sum_{a} n_a\,\rho\bigl((x_{t,a})_t,\,(R^{(h)}_{t,a})_t\bigr)}
     {\sum_{a} n_a},
\qquad
R^{(h)}_{t,a}=\frac{C_{t+h,a}}{C_{t,a}}-1,
\label{eq:ic}
\end{equation}
where $\rho$ is the Pearson correlation computed per asset over the scored
window, $C_{t,a}$ is the close price, and $n_a$ counts the observations of
asset $a$ for which both signal and forward return exist.

\subsection{The deterministic evaluator}\label{sec:evaluator}

Agents propose and fixed code evaluates; no quality signal originates inside
the model whose output is scored, since a model grading its own proposals
amplifies its own biases and argues persuasively for them
\citep{xu2024pride}. Every candidate alpha program is scored on the four-objective vector
\[
V_{\mathrm{eval}}
=
\bigl(F_1,\;\lvert\mathrm{IC}^{\mathrm{res}}\rvert,\;
F_{\mathrm{struct}},\;F_{\mathrm{pars}}\bigr).
\]
The first objective is marginal value. With $\mathcal B$ the current
collection of alphas and $\widehat f_{\mathcal B}$ a gradient-boosted combiner
(LightGBM, \citealp{ke2017lightgbm}) fitted on the in-sample window, the raw
quantity is the leave-one-covariate-out contrast on the validation window
$\mathcal V$,
\begin{equation}
F_{\mathrm{marg}}(X\mid\mathcal B)
=
\mathrm{IC}_{\mathcal V}\bigl(\widehat f_{\mathcal B\cup\{X\}}\bigr)
-
\mathrm{IC}_{\mathcal V}\bigl(\widehat f_{\mathcal B}\bigr).
\label{eq:loco}
\end{equation}
A nonlinear combiner is used here deliberately, since a conditioning
signal, a volatility state for instance, can carry no additive predictive
content and still raise the combined forecast through interactions; a
selection rule based on standalone IC would never admit it. This class isno corner case in practice; the hypothesis schema lets an alpha declare noexpected return direction at all. The scored
objective is $F_1=F_{\mathrm{marg}}-\pi_{\mathrm{plat}}-\pi_{\mathrm{pert}}
+b\,\kappa$, where $\pi_{\mathrm{plat}}$ is the IC lost under $\pm10\%$
jitter of every window constant, $\pi_{\mathrm{pert}}$ the IC lost under
injected noise of half the signal's own scale, and $b\,\kappa$ is a small
tie-breaker ($b=0.002$, $\kappa\in\{-1,0,+1\}$) for agreement between the
realised IC direction and the sign the hypothesis declared before
evaluation. The second objective is predictive independence. The
standardised candidate is regressed on the standardised signals of the
collection, and the objective is the absolute pooled IC of the residual,
\begin{equation}
\widehat\varepsilon^{X}_{t,a}
=
z^{X}_{t,a}-\widehat\beta_0-\sum_{j}\widehat\beta_j\,z^{X^{(j)}}_{t,a},
\qquad
\lvert\mathrm{IC}^{\mathrm{res}}\rvert
=
\bigl\lvert\mathrm{IC}_h\bigl(\widehat\varepsilon^{X}\bigr)\bigr\rvert,
\label{eq:residual}
\end{equation}
so a candidate scores here only through predictive content not spanned
linearly by what the collection already holds. The third objective is
structural novelty in program space. Programs are canonicalised into
abstract syntax trees, with temporaries inlined and numeric constants
mapped to typed placeholders so that retuned windows do not register as new
ideas \citep{tang2025alphaagent}, and with $S_{\mathrm{AST}}$ the
weighted-multiset Jaccard similarity \citep{leskovec2014mining} over canonical subtree fingerprints,
\begin{equation}
F_{\mathrm{struct}}(X\mid\mathcal B)
=
1-\max_{P\in\mathcal B} S_{\mathrm{AST}}(P_X,P).
\label{eq:struct}
\end{equation}
The fourth objective is parsimony, $F_{\mathrm{pars}}=-C(P_X)$ with
$C(P_X)$ the operator count of the canonical tree. Alongside the vector
the evaluator emits diagnostics - standalone and residual ICs, IC decay
across horizons, degradation between fit and validation windows, robustness
probes, nearest-neighbour identities - that are rendered by fixed rules into
a natural-language reflection brief for the mutation operators. Identical
diagnostics always produce identical text, so the model cannot bias the
channel it learns from.

\subsection{The knowledge graph}\label{sec:graph}

The corpus that the knowledge graph is based on contains 1{,}723 papers harvested from arXiv in three blocks:
price- and volume-based quantitative finance, the cross-sectional
fundamentals literature, and a deliberately unrestricted methods block from
statistics, machine learning and signal processing. The graph's central design decision is its unit. Papers are too coarse and
formulas too fine; the central node type is the \emph{mechanism}, a short
causal story for why a return pattern should exist, extracted by one
structured LLM call per paper (Claude Haiku~4.5; the full pass cost about
\$13). Formally the graph is a directed graph over five node types -
papers, mechanisms, named anomalies, the alphas of the current collection,
and data fields - joined by typed edges. A paper \emph{proposes} a mechanism
and \emph{documents} an anomaly, a mechanism \emph{needs} data fields and is
\emph{related to} other mechanisms, an alpha \emph{realises} a mechanism and
\emph{uses} fields, and two alphas are joined by a \emph{corr} edge when the
absolute correlation of their realised signals exceeds $0.3$. The first
four relations form the semantic layer, extracted once from the corpus with
invented field names discarded and mechanism names canonicalised; the last
three form the quantitative layer, recomputed deterministically from the
population, so the graph joins a map of the literature to a live
description of what the current collection exploits. The frozen snapshot
used by every experiment organises the corpus into 2{,}296 mechanism nodes
and 81 anomaly nodes over 54 field nodes with 8{,}363 edges.

The first partitions the semantic layer
into communities using the modularity-based Louvain method
\citep{blondel2008fast}. A community $c$ is a group of nodes with many
edges inside the group and few to the rest of the graph, which on this
layer means a cluster of papers together with the related mechanisms they
propose. Each community receives a short focus brief summarising that
mechanism family.  Writing
$P(m)$ for the papers proposing mechanism $m$ and $X(m)$ for the alphas
realising it, a mechanism is a computable gap if $|P(m)|\ge 1$,
$X(m)=\emptyset$, and its declared field requirements lie in the run's data
scope; gaps are ranked by paper support $|P(m)|$, and communities $c$ are
ranked thinnest-covered first by the coverage ratio
$\gamma(c)=\sum_{m\in c}\lvert X(m)\rvert\,/\,\#\{\text{papers in }c\}$, For
a run with $k$ mechanism groups, the $k$ thinnest communities each define a
subpopulation whose focus brief, community summary plus its most-supported
computable gaps, is appended to every hypothesis and mutation prompt issued
inside the group. Retrieval then grounds each seed hypothesis in the four
papers most similar to the group's query document, every returned hypothesis
is a structured object carrying mechanism, rationale, declared sign, horizon
and cited papers, and citations outside the retrieved set are removed as
fabricated \citep{walters2023fabrication,lewis2020retrieval}.

\subsection{Generation, validation and selection}\label{sec:selection}

Accepted hypotheses are implemented as Python programs against a fixed
program interface, with an allow-listed import surface and a static validator
that refuses the constructs most often responsible for accidental
look-ahead, negative shift periods, centred rolling windows, estimators
fitted inside the signal computation. After an incident described in
Section~\ref{sec:contamination}, a dynamic causality gate additionally
recomputes every published alpha on a truncated panel and rejects it if any
pre-truncation value changes. Selection is NSGA-II \citep{deb2002fast}, the standard multi-objective
genetic algorithm that ranks candidates by non-domination on the
four-objective vector and breaks ties toward sparsely populated regions of
the front. This way no fixed exchange rate between objectives is ever chosen and
a conditioning alpha with near-zero standalone IC can survive on its
independence. It runs within demes nested inside mechanism groups with
ring migration, so diversity is maintained at the level of economic
content; each group's non-dominated archive contributes to the published
collection. Between generations, parents are drawn by binary tournament
under the domination order, and each child is produced by one of four
operators, an LLM mutation of one parent (probability $0.55$), an LLM
crossover of two ($0.22$), a deterministic window jitter ($0.14$), or a
cross-group synthesis ($0.10$)\footnote{The weights do not sum exactly to one because they are rounded.
The mix originally contained the three within-group operators only;
cross-group synthesis was added later at probability $0.10$, and the
remaining weights were scaled down proportionally. The weights were set by judgment before the experiments, a
deliberately dominant share for LLM mutation and smaller shares for the
remaining operators, and were not tuned empirically; no sensitivity study
over the mix was run.}, the only channel through which material
crosses mechanism groups. The mutation prompt carries the parent's
hypothesis, source code and a reflection brief rendered by fixed rules from
its evaluation diagnostics, so the model proposes an informed revision
rather than a blind edit; the crossover prompt requires a child whose
interaction carries predictive content neither parent has alone. Every
child passes the same validation and evaluation as a seed, and whenever the
data frontier of Section~\ref{sec:preq} advances, all archive members are
re-scored on the enlarged window, so early admission earns no tenure. An optional
adversarial-review stage, consisting of a skeptic attacking mechanism soundness,
look-ahead, crowding and redundancy, and a moderator issuing
accept/revise/reject verdicts, can be interposed between hypothesis and
implementation; it is off by default and priced by the ablation.

\subsection{Trial accounting and deflation}\label{sec:deflation}

Every candidate whose evaluation completes increments the trial count
$\Ntr$, whether or not it survives; failed compilations do not, since they
never yield a selectable statistic. Following the expected-maximum logic of
the deflated Sharpe ratio \citep{bailey2014deflated}, reported records carry
a deflated counterpart obtained by subtracting a luck term
$\sqrt{2\ln(2\Ntr)}\,\widehat\sigma$, where $\widehat\sigma$ is the standard
error of the pooled record; the raw count is used deliberately, since it is
the only choice whose luck term cannot understate the expected maximum under
any dependence structure among trials. Deflation is applied at publication
to the collection-level record, never as a per-candidate gate, which would
systematically remove exactly the conditioning alphas the marginal-value
objective exists to keep.

\subsection{Progressive reveal and the prequential record}\label{sec:preq}

The controls above operate per candidate; the search process as a whole
still adapts to whatever window scores it. The development window therefore
grows over the run. At generation~0 the visible window covers 2010 to March
2015; through generation~10 the frontier advances to July 2021 in ten
blocks; and in generations 11--20 each generation first scores the current
collection on the next unseen block of 126 trading days and only then
reveals it, advancing to July 2026. The result is a sequence of ten
out-of-sample block ICs, each computed from a collection finalised before
the block's first date was visible to any component of the search, in the
sense of the prequential principle \citep{dawid1984present}. These block
scores need no deflation, since the number of trials performed on seen data
has no bearing on a correlation measured on data that did not yet exist for
the search; the deflated columns we report nonetheless charge the entire
search against its record, so that every conclusion below survives the
conservative reading.

\subsection{A non-agentic baseline}\label{sec:gp}

The value of the language model itself is priced by a genetic-programming
miner that reuses the machinery verbatim, the same panel, reveal schedule,
evaluator, selection layer and trial accounting, and replaces only the
proposal layer with typed random expression trees over a grammar of 23
operators, evolved by subtree crossover and mutation with ramped
half-and-half initialisation \citep{koza1994genetic}. Its two structural
asymmetries, one mechanism group instead of eight and a closed grammar
instead of an open implementation space, both follow from the absence of an
economic prior, which is precisely what the baseline is meant to price.

\section{Experimental design}\label{sec:design}

\begin{table}[t]
\centering
\small
\begin{tabular}{clcccc}
\toprule
\# & Configuration & Knowledge graph & Papers & Evolution & Review \\
\midrule
1 & ungrounded ideation      & no     & no        & no        & no  \\
2 & random papers            & no     & 24 random & no        & no  \\
3 & graph briefs only        & briefs & no        & no        & no  \\
4 & grounded ideation        & yes    & yes       & no        & no  \\
\midrule
5 & ungrounded + evolution   & no     & no        & 20 gen.   & no  \\
6 & full system              & yes    & yes       & 20 gen.   & no  \\
\midrule
7 & full system + review     & yes    & yes       & 20 gen.   & yes \\
8 & grounded ideation + review & yes  & yes       & no        & yes \\
\midrule
9 & genetic programming      & \multicolumn{2}{c}{none (random trees)} & 20 gen. & no \\
\bottomrule
\end{tabular}
\caption{The nine arms of the ablation ladder. All arms share the panel, the
horizon, the reveal schedule, the evaluator and the archive caps; all
language-model arms use GPT-5.6~Terra. Arms 1--4 form a $2\times2$ design
over the two grounding sources, arms 5--6 add evolution, arms 7--8 add
adversarial review against matched controls, and arm 9 removes the language
model entirely.}
\label{tab:arms}
\end{table}

Table~\ref{tab:arms} lists the arms. Everything else is held fixed. Every
arm researches the identical panel at the identical horizon under the
identical two-phase reveal schedule, is scored by the identical evaluator,
and publishes the union of its Pareto archives. The graph arms resolve their
mechanism groups from one frozen snapshot, verified to yield the same eight
groups with the same focus briefs in every arm that uses it, and no arm
writes provenance back into the snapshot. All arms use eight groups of three
demes and request 96 seed ideas; the evolution arms add 48 children per
generation for twenty generations. The research model is GPT-5.6~Terra
throughout, except the GP baseline (none) and the contamination probes of
Section~\ref{sec:contamination} (GPT-4o-mini). The exact configuration of
every arm, together with the frozen graph snapshot the graph arms resolve
against, ships with the repository \citep{wuerker2026repo}.

\paragraph{Reported quantities.} For each arm we report, over the ten
walk-forward blocks $\mathcal W_1,\dots,\mathcal W_{10}$ spanning July 2021
to July 2026: the prequential record, the mean block IC of the run's own
LightGBM combiner refitted before each block, with the hit rate $H$ (share
of positive blocks); the walk-forward record of a sparse linear combiner, a
Lasso \citep{tibshirani1996regression} refitted point-in-time before each
block with its penalty chosen by contiguous four-fold cross-validation
inside the fit window; the deflated counterpart $\ICdefl$ of each record
under the convention of Section~\ref{sec:deflation}, computed from the arm's
full trial count and the pooled observation count of the record
($n_{\mathrm{obs}}=127{,}911$, identical across arms); the per-alpha median
absolute mean-block IC and the sign-flip share $\Phi$, the fraction of
members whose fit-window IC direction does not survive deployment; the
collection size $|\mathcal B|$ and the mean absolute pairwise correlation
$\overline{|\rho|}$; and the cost, the trial count $\Ntr$ and the metered
LLM spend in US dollars. The effective number of independent alphas in a
collection is measured by the participation ratio of the eigenvalue
spectrum $\lambda_1,\dots,\lambda_n$ of the members' correlation matrix,
\begin{equation}
\Neff
=
\frac{\bigl(\sum_i \lambda_i\bigr)^2}{\sum_i \lambda_i^2}
=
\frac{n^2}{\sum_i \lambda_i^2},
\label{eq:neff}
\end{equation}
which equals $n$ when the members are mutually uncorrelated and falls
toward one as variance concentrates in a single direction; it is the
spectral analogue of the effective number of bets
\citep{meucci2009managing}. The Lasso walk-forward record is the primary
deployable measure throughout, since for every collection produced by the
system it is at least as good as the nonlinear record; the prequential
LightGBM record remains the honest self-record of each run as configured.
Arm-level sampling variability is addressed by replication. Arms 1, 4 and 6
were each run three times with otherwise identical configurations, such that the only thing changing the results were the non-deterministic LLM responses. The
three-run means are reported alongside the single-run ladder
(Table~\ref{tab:headline}).

\section{Results}\label{sec:results}

\begin{figure}[!t]
    \centering
    \begin{subfigure}{0.48\textwidth}
        \includegraphics[width=\textwidth,height=0.28\textheight,keepaspectratio]{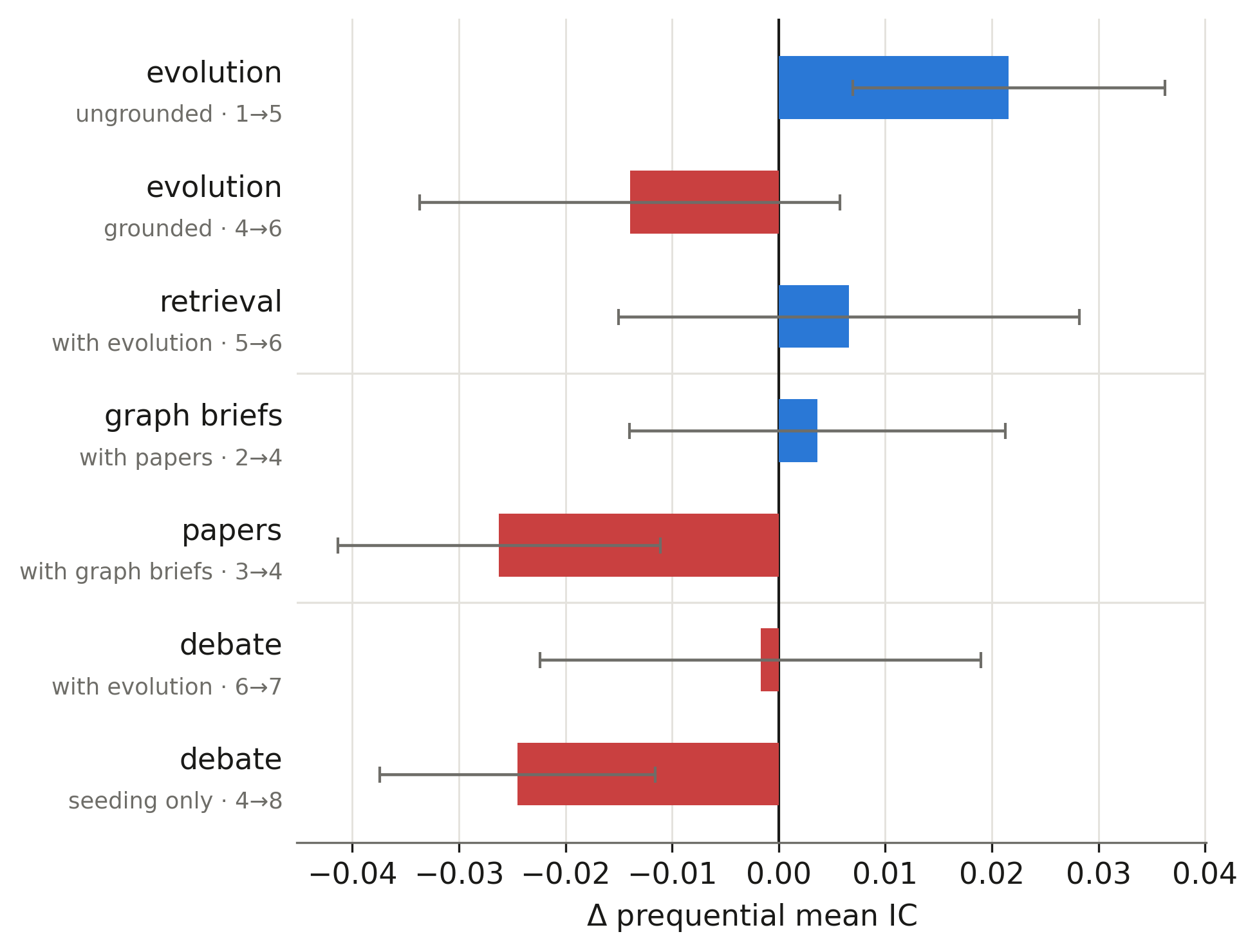}
        \caption{Prequential IC (LightGBM)}
    \end{subfigure}\hfill
    \begin{subfigure}{0.48\textwidth}
        \includegraphics[width=\textwidth,height=0.28\textheight,keepaspectratio]{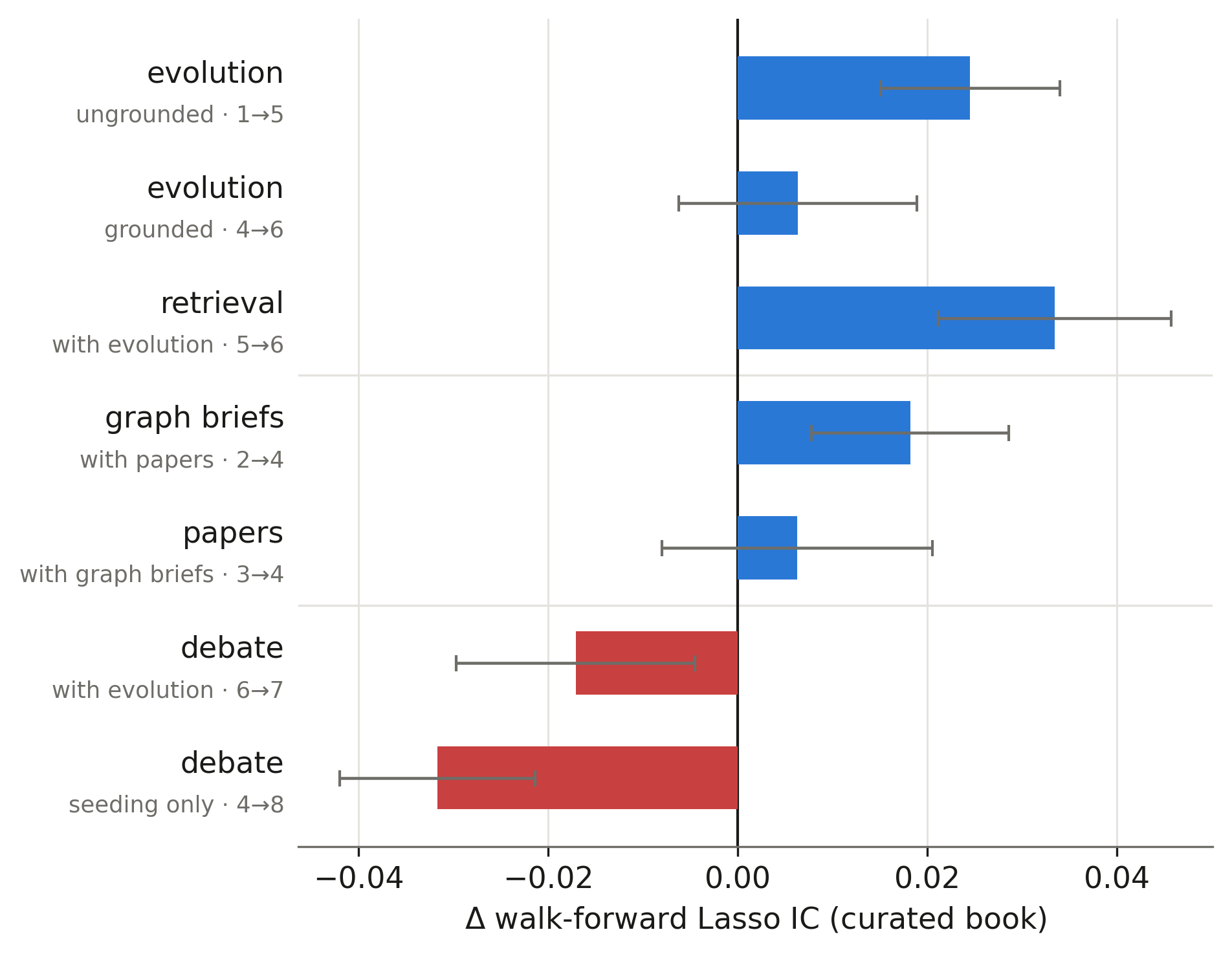}
        \caption{Walk-forward Lasso IC}
    \end{subfigure}

    \vspace{0.5em}

    \begin{subfigure}{0.48\textwidth}
        \includegraphics[width=\textwidth,height=0.28\textheight,keepaspectratio]{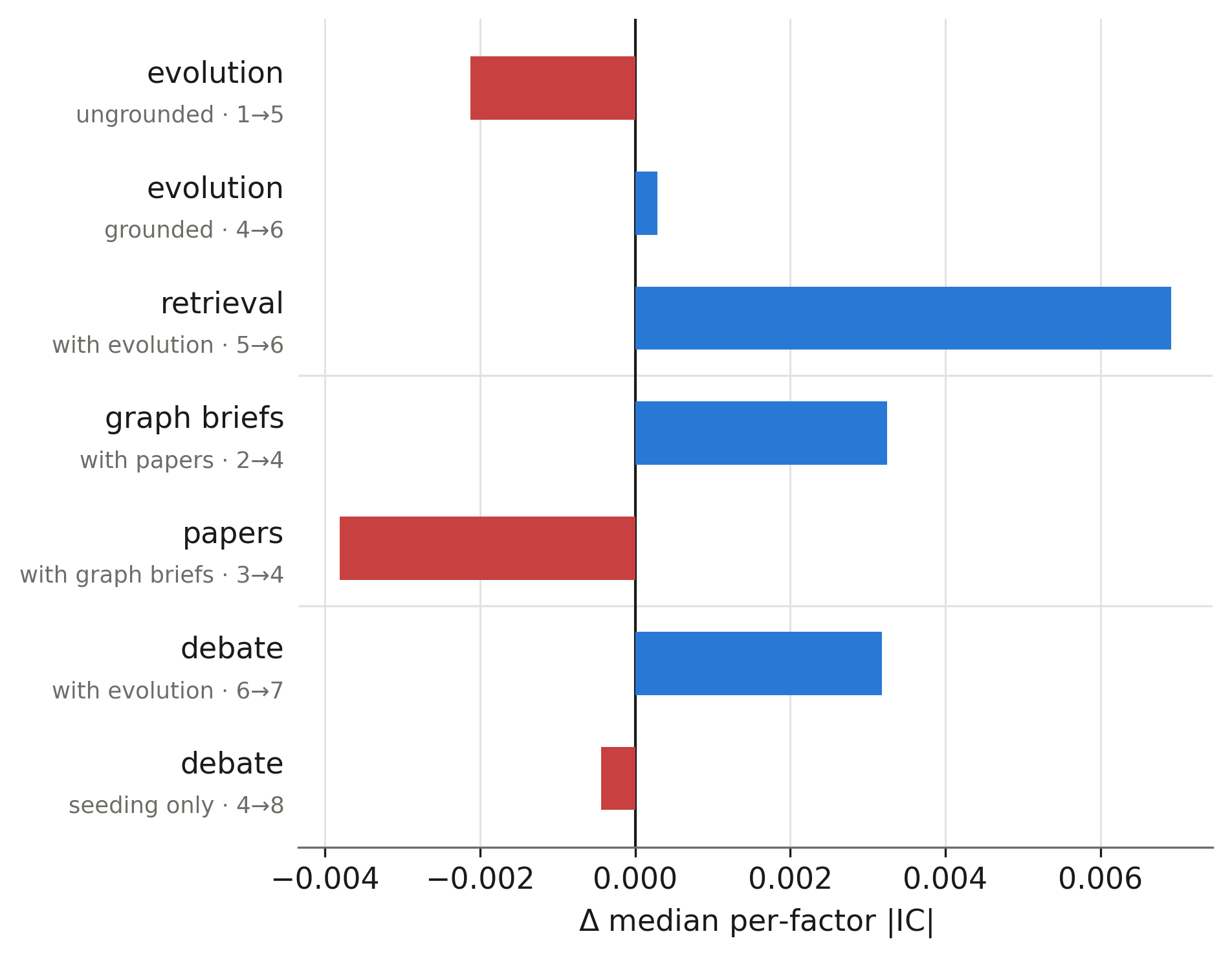}
        \caption{Median per-alpha $|\mathrm{IC}|$}
    \end{subfigure}\hfill
    \begin{subfigure}{0.48\textwidth}
        \includegraphics[width=\textwidth,height=0.28\textheight,keepaspectratio]{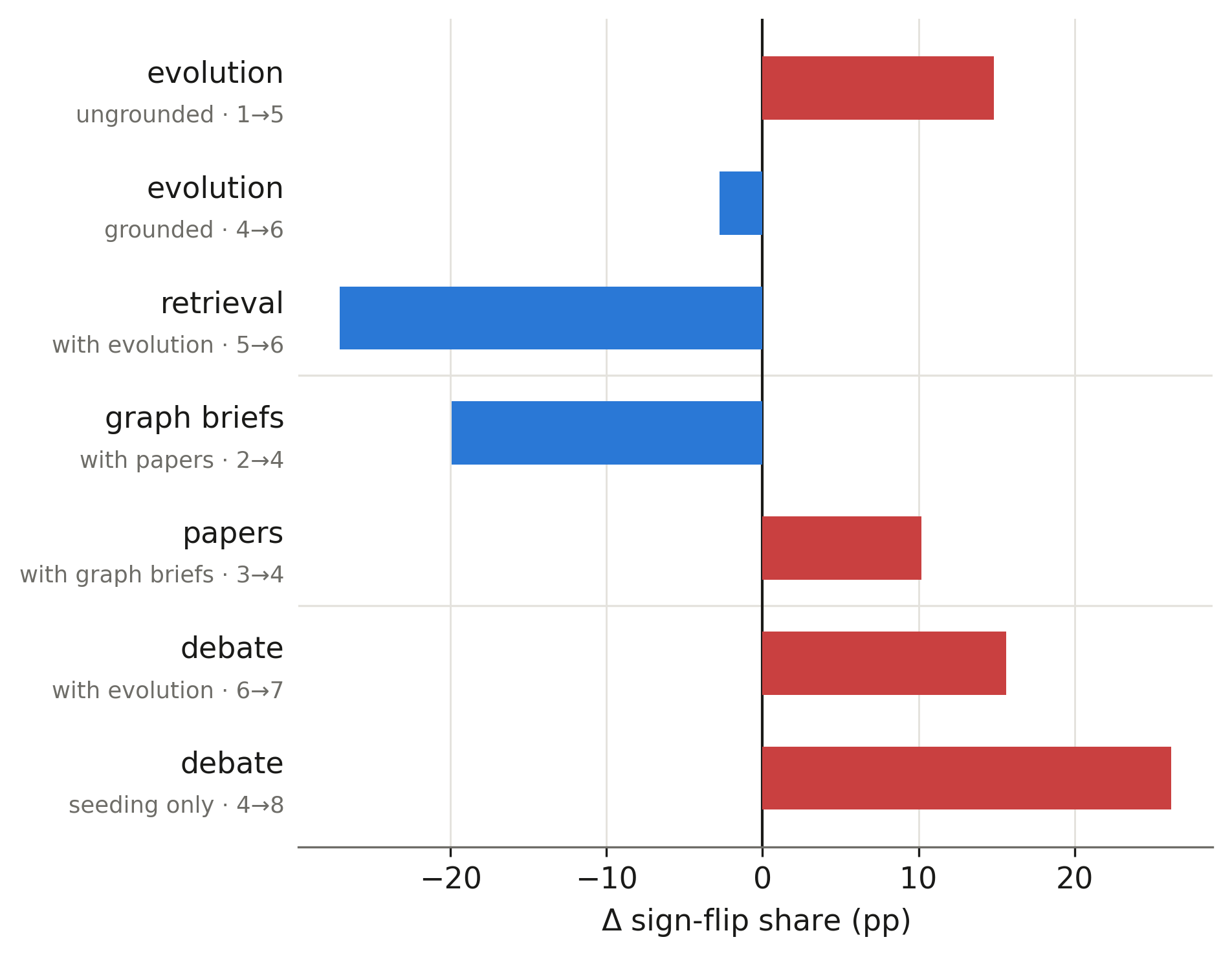}
        \caption{Sign-flip share}
    \end{subfigure}

    \vspace{0.5em}

    \begin{subfigure}{0.48\textwidth}
        \includegraphics[width=\textwidth,height=0.28\textheight,keepaspectratio]{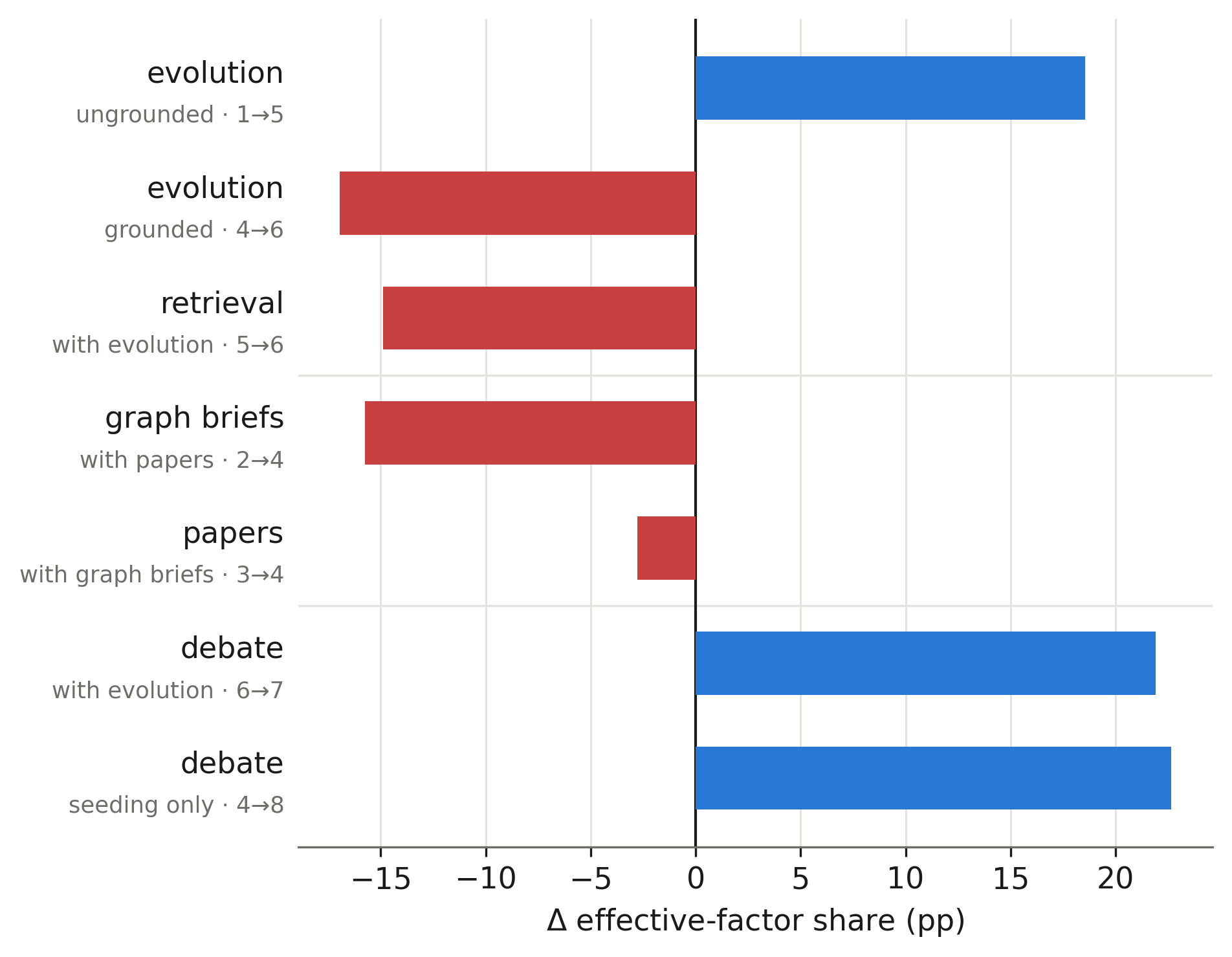}
        \caption{Effective-alpha share}
    \end{subfigure}\hfill
    \begin{subfigure}{0.48\textwidth}
        \includegraphics[width=\textwidth,height=0.28\textheight,keepaspectratio]{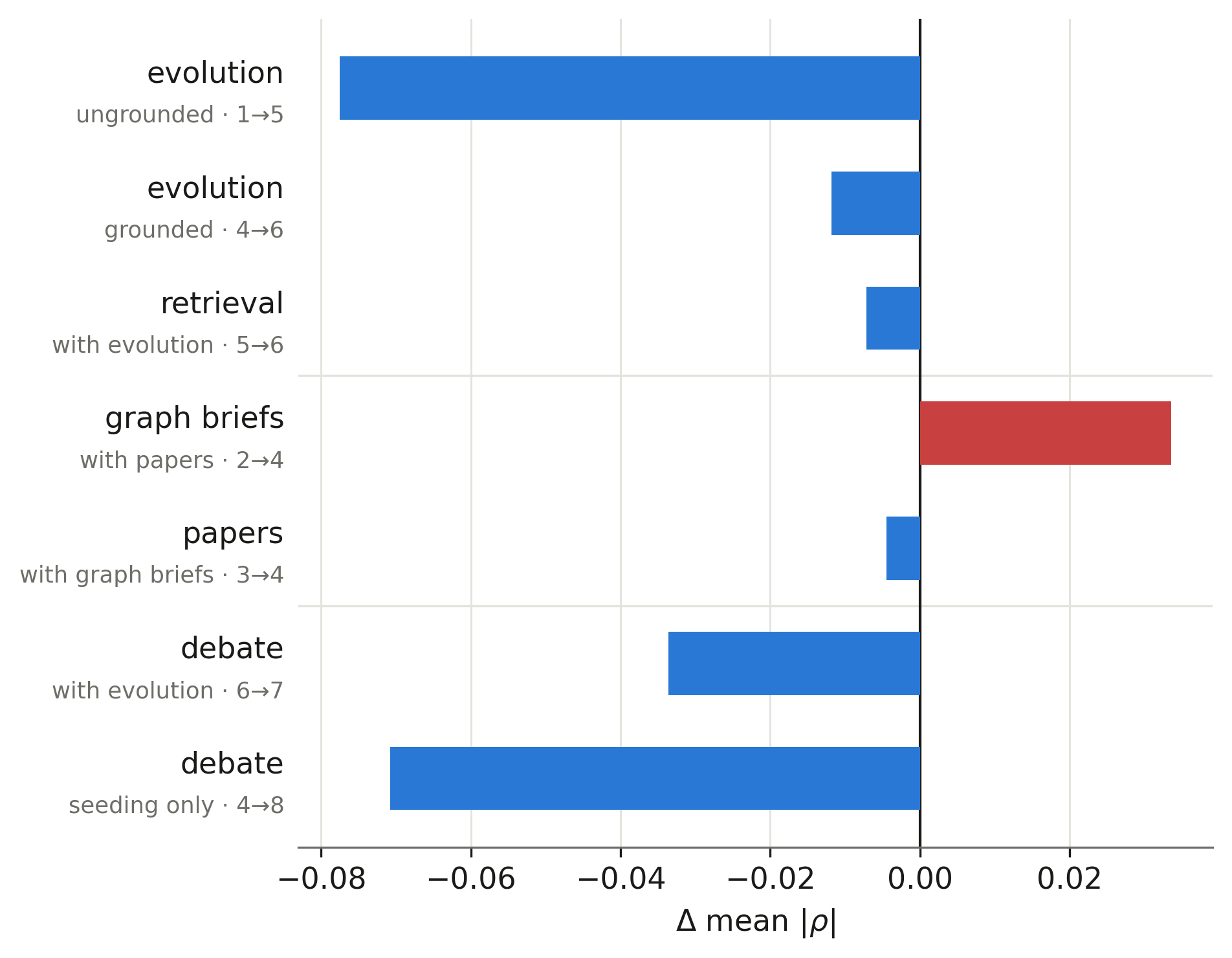}
        \caption{Mean absolute pairwise correlation}
    \end{subfigure}
\caption{Ablation deltas. Each bar shows how one metric changes when exactly
one component is switched on with everything else held fixed; $4\to6$ is the
change from arm~4 to arm~6 of Table~\ref{tab:results}. Blue bars are
improvements, red bars deteriorations; for the sign-flip share and the mean
correlation a decrease is the improvement. Where both arms carry a per-block
record, the error bar gives the combined block-level standard error of the
two records.}
\label{fig:deltas}
\end{figure}

Table~\ref{tab:results} is the single source of truth for this section,
reporting every quantity of Section~\ref{sec:design} for the nine ladder
arms, the model-quality probes, and the benchmark. Because it carries
fourteen columns and thirteen rows, its most important results are distilled
into Table~\ref{tab:headline}, reduced to the arms and quantities that carry
the conclusions of this paper, and that distilled table serves a second
purpose. Its three ladder arms were each run three times with otherwise
identical configurations and its rows report the means over these runs,
whereas Table~\ref{tab:results} reports one run per arm. The means reproduce
the single-run picture in every reported quantity, so no conclusion below
depends on a single lucky draw. Figure~\ref{fig:deltas} presents the ladder
as one-component contrasts.

\begin{table}[t]
\centering
\small
\begin{tabular}{l cccc ccc c}
\toprule
Arm & $\overline{\mathrm{IC}}_{\mathrm{Lasso}}$ & $\ICdefl$ &
$\mathrm{med}\,|\overline{\mathrm{IC}}|$ & $|\mathcal B|$ & $\Neff$ &
$\Neff/|\mathcal B|$ & $\overline{|\rho|}$ & \$ \\
\midrule
1 ungrounded & 0.018 & 0.012 & 0.005 & 25 & 9.1 & 0.36 & 0.18 & 6.30 \\
4 grounded ideation      & 0.062 & 0.054 & 0.012 & 24 & 14.0 & 0.58 & 0.09 & 9.18 \\
6 full system            & 0.067 & 0.057 & 0.013 & 43 & 18.7 & 0.43 & 0.10 & 77.28 \\
\midrule
101 alphas               & 0.067 & --    & 0.021 & 101 & 7.6 & 0.08 & 0.26 & 0.00 \\
\bottomrule
\end{tabular}
\caption{Headline results with replication. Arms 1, 4 and 6 were each run
three times with otherwise identical configurations, and their rows report
the mean over the three runs; the benchmark row is a single record. Reading:
a language model without grounding or evolution is not competitive (arm 1);
grounded ideation and the full evolutionary system produce collections of
similar quality, so the eightfold cost and trial-count difference decides
between them (arms 4 and 6); and both match the published benchmark under
the deployment combiner while holding far less redundant collections, at
per-alpha quality below the benchmark's.}
\label{tab:headline}
\end{table}

\begin{table}[t]
\centering
\scriptsize
\setlength{\tabcolsep}{4.2pt}
\begin{tabular}{l rrc rrc rr rrr rr}
\toprule
& \multicolumn{3}{c}{Prequential (LightGBM)} & \multicolumn{3}{c}{Walk-forward (Lasso)} & \multicolumn{2}{c}{Per alpha} & \multicolumn{3}{c}{Independence} & \multicolumn{2}{c}{Cost}\\
\cmidrule(lr){2-4}\cmidrule(lr){5-7}\cmidrule(lr){8-9}\cmidrule(lr){10-12}\cmidrule(lr){13-14}
Arm & $\overline{\mathrm{IC}}$ & $\ICdefl$ & $H$ & $\overline{\mathrm{IC}}$ & $\ICdefl$ & $H$ & $\mathrm{med}|\overline{\mathrm{IC}}|$ & $\Phi$ & $|\mathcal B|$ & $\Neff$ & $\overline{|\rho|}$ & $\Ntr$ & \$ \\
\midrule
1  & 0.0070 & 0.0000 & 0.6 & 0.0138 & 0.0055 & 0.8 & 0.0067 & 0.33 & 28 & 9.5 & 0.17 & 86 & 6.41 \\
2  & 0.0455 & 0.0374 & 0.8 & 0.0472 & 0.0391 & 1.0 & 0.0079 & 0.44 & 16 & 11.4 & 0.07 & 69 & 15.90 \\
3  & 0.0754 & 0.0671 & 1.0 & 0.0591 & 0.0508 & 1.0 & 0.0150 & 0.14 & 22 & 12.8 & 0.10 & 85 & 9.31 \\
3b$^{\mathrm{m}}$ & 0.0492 & 0.0411 & 1.0 & 0.0537 & 0.0456 & 1.0 & 0.0130 & 0.33 & 24 & 4.6 & 0.27 & 67 & 0.27 \\
4  & 0.0491 & 0.0408 & 1.0 & 0.0653 & 0.0570 & 1.0 & 0.0112 & 0.24 & 22 & 12.2 & 0.10 & 86 & 14.79 \\
4b$^{\mathrm{m}\ddagger\ddagger}$ & 0.2414 & 0.2328 & 1.0 & 0.2468 & 0.2382 & 1.0 & 0.0060 & 0.35 & 27 & 8.1 & 0.17 & 113 & 0.33 \\
\midrule
5  & 0.0286 & 0.0183 & 0.7 & 0.0383 & 0.0280 & 1.0 & 0.0045 & 0.48 & 27 & 14.5 & 0.09 & 856 & 105.66 \\
6  & 0.0352 & 0.0249 & 0.8 & 0.0717 & 0.0614 & 1.0 & 0.0114 & 0.21 & 57 & 22.0 & 0.09 & 890 & 98.44 \\
\midrule
7  & 0.0335 & 0.0233 & 0.8 & 0.0546 & 0.0444 & 0.9 & 0.0146 & 0.37 & 36 & 21.2 & 0.05 & 732 & 195.03 \\
8  & 0.0246 & 0.0159 & 0.8 & 0.0337 & 0.0250 & 1.0 & 0.0107 & 0.50 & 19 & 14.1 & 0.03 & 128 & 40.50 \\
\midrule
9$^{\ddagger}$ & 0.1437 & 0.1335 & 1.0 & 0.2624 & 0.2522 & 1.0 & 0.0088 & 0.00 & 14 & 6.5 & 0.20 & 813 & 0.00 \\
9b$^{\ddagger}$ & 0.0415$^{\dagger}$ & 0.0313 & 0.9 & 0.0515 & 0.0413 & 1.0 & 0.0057 & 0.60 & 57 & 6.4 & 0.21 & 813 & 0.00 \\
\midrule
101 alphas & 0.0721$^{\dagger}$ & -- & 1.0 & 0.0670 & -- & 1.0 & 0.0207 & 0.11 & 101 & 7.6 & 0.26 & -- & 0.00 \\
\bottomrule
\end{tabular}
\caption{Results of the ablation ladder. Arms are numbered as in
Table~\ref{tab:arms}; rows marked $^{\mathrm{m}}$ use GPT-4o-mini
(Section~\ref{sec:contamination}), with 3b repeating arm~3 and 4b repeating
arm~4. Row 9b is the level-cleaned rerun
of the GP baseline, and the last row is the fixed collection of 101
formulaic alphas \citep{kakushadze2016formulaic}. $\ICdefl$ subtracts the
luck term of Section~\ref{sec:deflation} computed from the arm's full trial
count and the pooled observation count of the record
($n_{\mathrm{obs}}=127{,}911$, identical across arms); the benchmark carries
no trial count, so no deflated value exists for it. $^{\dagger}$~A fixed
collection performs no prequential refit of its own; the point-in-time
LightGBM race on the same blocks stands in its place. $^{\ddagger}$~The raw
record of arm 9 is an artefact of the evaluation metric on near-integrated
signals, not predictive power; row 9b is the comparable value
(Section~\ref{sec:benchmarks}). $^{\ddagger\ddagger}$~Invalidated by literal
look-ahead in the run's top alpha; Section~\ref{sec:contamination} gives the diagnosis and corrected rescore.}
\label{tab:results}
\end{table}

\subsection{Which components carry the value}\label{sec:value}

\paragraph{An ungrounded model is not competitive.} Arm~1 asks the language model to invent alphas with no grounding, no
evolution and no review, and it produces the weakest collection of the
ladder. Per-alpha quality is the lowest of the GPT-5.6~Terra arms, and a
third of the members flip sign out of sample. Deflation removes what is
left, since the luck term of the arm's own 86 trials consumes the
prequential record entirely. Every structured arm improves on this
baseline, and the replication means of Table~\ref{tab:headline} confirm
the gap across seeds. Whatever
alpha-research ability the model has, prompting alone does not access it.

\paragraph{Evolution earns its cost only on ungrounded ideas.} Twenty
generations on ungrounded seeds (arm 1 to 5) lift both combined records and
transform the structure of the collection, halving the mean pairwise
correlation. The same operation on grounded seeds (arm 4 to 6) changes the
Lasso record only slightly, $0.065$ to $0.072$, worsens the prequential
record, and reduces the
effective-alpha share from $0.55$ to $0.39$; the diversity evolution
created in the ungrounded setting is already supplied by the eight mechanism
groups. The cost side is not close. Arm~6 spends \$98 and 890 trials against
arm~4's \$15 and 86, the larger trial count carries a visibly larger
deflation, narrowing the deflated Lasso gap to $0.061$ against $0.057$, and
an effective alpha costs about \$1.2 in arm~4 against \$4.5 in arm~6.
Grounded one-shot ideation is the preferred configuration, similar in
quality, an order of magnitude cheaper, and statistically easier to defend.

\paragraph{Grounding decomposes.} Within the $2\times2$ ideation block of arms 1 to 4,
every form of grounding improves on arm~1 by a wide margin, the largest
single effect in the table. The graph contributes more than the papers.
Choosing the papers based on the knowledge graph (arm 2 to 4) improves both combined records
and both per-alpha statistics; adding papers to graph briefs (arm 3 to 4)
improves the Lasso record from $0.059$ to $0.065$ but worsens the
prequential record and the per-alpha statistics. Arm~3, graph briefs with
no retrieved papers at all, is the strongest ideation arm on the prequential
record, which raises the concern that ideas invented from the model's
internal knowledge profit from training-corpus memory of the evaluation
period; row 3b bounds this. Repeating arm~3 with GPT-4o-mini, whose training
data ends in October 2023 and covers at most four of the ten blocks, retains
a mean IC under the Lasso of $0.054$ with ten positive blocks and no degradation
pattern at the cutoff boundary, so the strength of graph-briefed ideation
does not appear to be remembered performance. The random-papers arm~2 is
instructive in the opposite direction. Its 24 randomly drawn papers happened
to span 24 distinct graph communities, and the resulting collection is the
most internally independent of the four, yet it is the weakest grounded arm
on every quality measure, because random coverage spends its budget on
thinly documented corners of the literature; breadth alone is not the
mechanism, well-supported breadth is. The contrast also indicates how the
grounding advantage would scale with a growing graph. What separates the
graph-steered arms from arm~2 is not how much literature they see but how
the search over it is weighted, so enlarging the corpus should pay
primarily through better-supported paper counts for the gap ranking rather
than through breadth as such.

\paragraph{Adversarial review helps nowhere.} With evolution (arm 6 to 7)
the debate stage lowers the Lasso record from $0.072$ to $0.055$ and doubles
the spend to \$195; without it (arm 8 against its matched seeding-only
control) it lowers both records and half the resulting collection flips sign
out of sample. A critic that is forbidden to judge empirical merit, which it
must be, since the evaluator exists precisely so that no language model
grades candidates, can only remove candidates before evidence, and what it
removes is evidently not what the harness would have rejected.

\subsection{Out-of-universe validation on the TSX 60}\label{sec:transfer}

\begin{table}[t]
\centering
\small
\begin{tabular}{l cccccccc}
\toprule
Arm & $\overline{\mathrm{IC}}_{\mathrm{Lasso}}$ & $\ICdefl$ &
$\mathrm{med}\,|\overline{\mathrm{IC}}|$ & $|\mathcal B|$ & $\Neff$ &
$\Neff/|\mathcal B|$ & $\overline{|\rho|}$ & \$ \\
\midrule
1 ungrounded        & 0.0086 & 0.0000 & 0.0050 & 27 & 18.3 & 0.68 & 0.07 & 6.41 \\
4 grounded ideation & 0.0559 & 0.0448 & 0.0106 & 22 & 16.4 & 0.75 & 0.07 & 14.79 \\
6 full system       & 0.0534 & 0.0340 & 0.0115 & 57 & 35.8 & 0.63 & 0.06 & 98.44 \\
\midrule
101 alphas          & 0.0509 & --     & 0.0228 & 101 & 27.5 & 0.27 & 0.11 & 0.00 \\
\bottomrule
\end{tabular}
\caption{Out-of-universe validation on the S\&P/TSX~60. The most important
runs of Table~\ref{tab:results}, recomputed unchanged on the TSX~60 panel
over the identical period and scored under the identical walk-forward
protocol; quantities as in Table~\ref{tab:headline}, with the independence
statistics computed on the transfer panel. The universe is the August 2026
membership held fixed over the span, so the panel is survivorship-selected;
every collection, the benchmark included, shares this bias, and the numbers
are read as a relative comparison of fixed alpha sets rather than as a
tradable record. The values decrease across all sets relative to the
Nasdaq-100, with the relative ordering and the main findings persisting.}
\label{tab:tsx}
\end{table}

Every record so far was measured on the universe the alphas were
researched on. As a check of the transferability of what the system finds,
the finished collections of arms 1, 4 and 6 and the 101 formulaic alphas
were recomputed, unchanged, on a second universe, the sixty constituents of
the Toronto Stock Exchange 60 index, over the identical period and under
the identical walk-forward protocol and combiners. Except for Shopify,
listed in both universes from May 2025 onward, no component of any run ever
saw a single observation of this panel, during research or during
selection, so these records are out of sample in every respect at once,
across time, across names and across the market the alphas' mechanisms
were conceived against.

Table~\ref{tab:tsx} shows that the picture carries over. The levels are
somewhat lower throughout, and they are lower for the 101 formulaic alphas
as well, so the attenuation reflects the harder panel rather than a
property of the researched collections. The relations that carry the
conclusions of this section are unchanged. The ungrounded arm remains far
behind, the grounded arms remain close to each other and to the benchmark
on the combined record, and the diversity advantage of the researched
collections persists, while the benchmark's per-alpha quality, driven by a
set of highly correlated and strongly performing members, remains ahead. A
collection whose record survives transfer to a market it was never fitted
to, never selected on and never conceived for is difficult to explain as an
artefact of its development sample, which is the purpose of this check.

\subsection{The benchmarks}\label{sec:benchmarks}

\begin{figure}[t]
    \centering
    \begin{subfigure}{0.49\textwidth}
        \includegraphics[width=\textwidth]{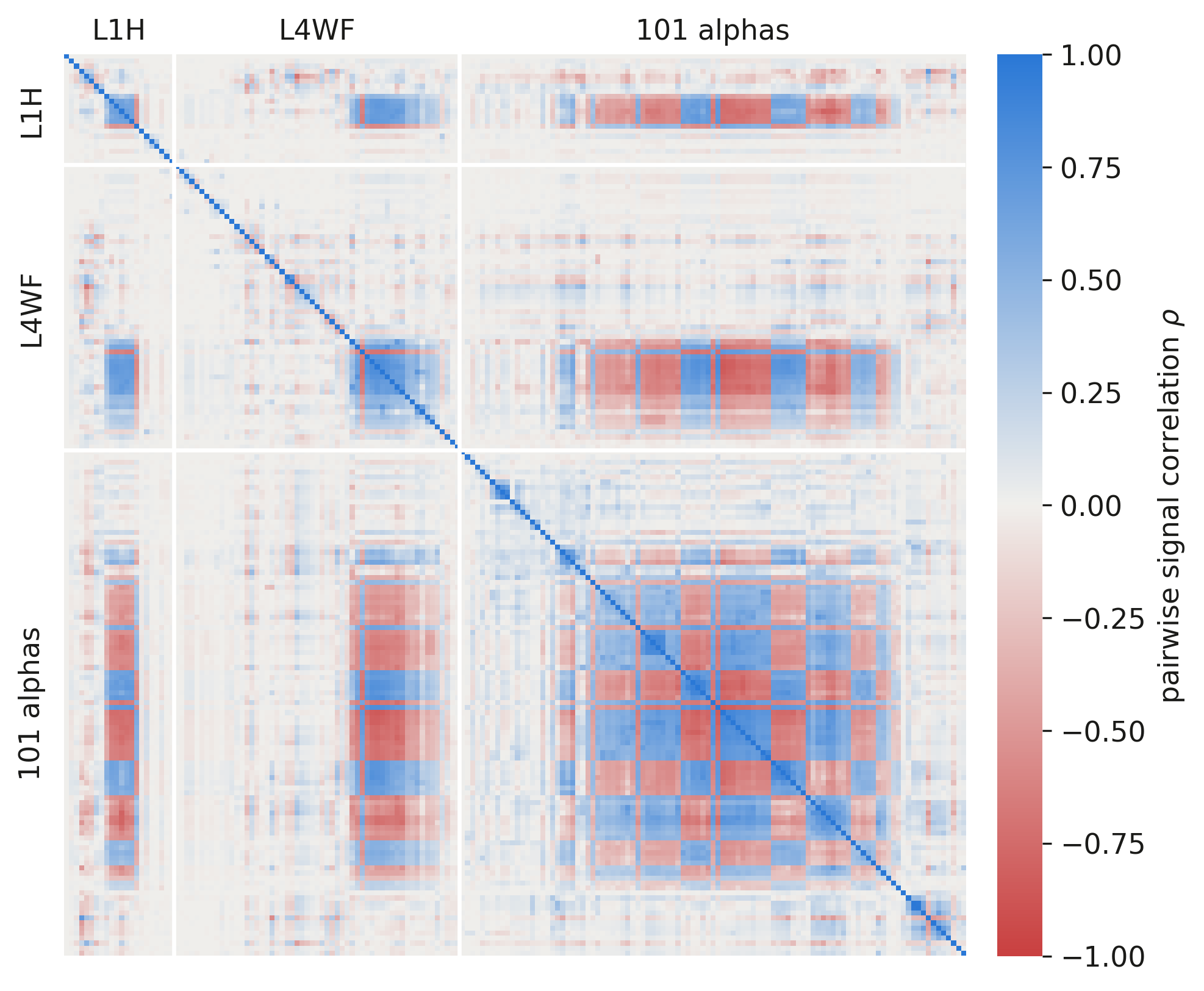}
        \caption{Joint correlation matrix of the three collections}
    \end{subfigure}\hfill
    \begin{subfigure}{0.49\textwidth}
        \includegraphics[width=\textwidth]{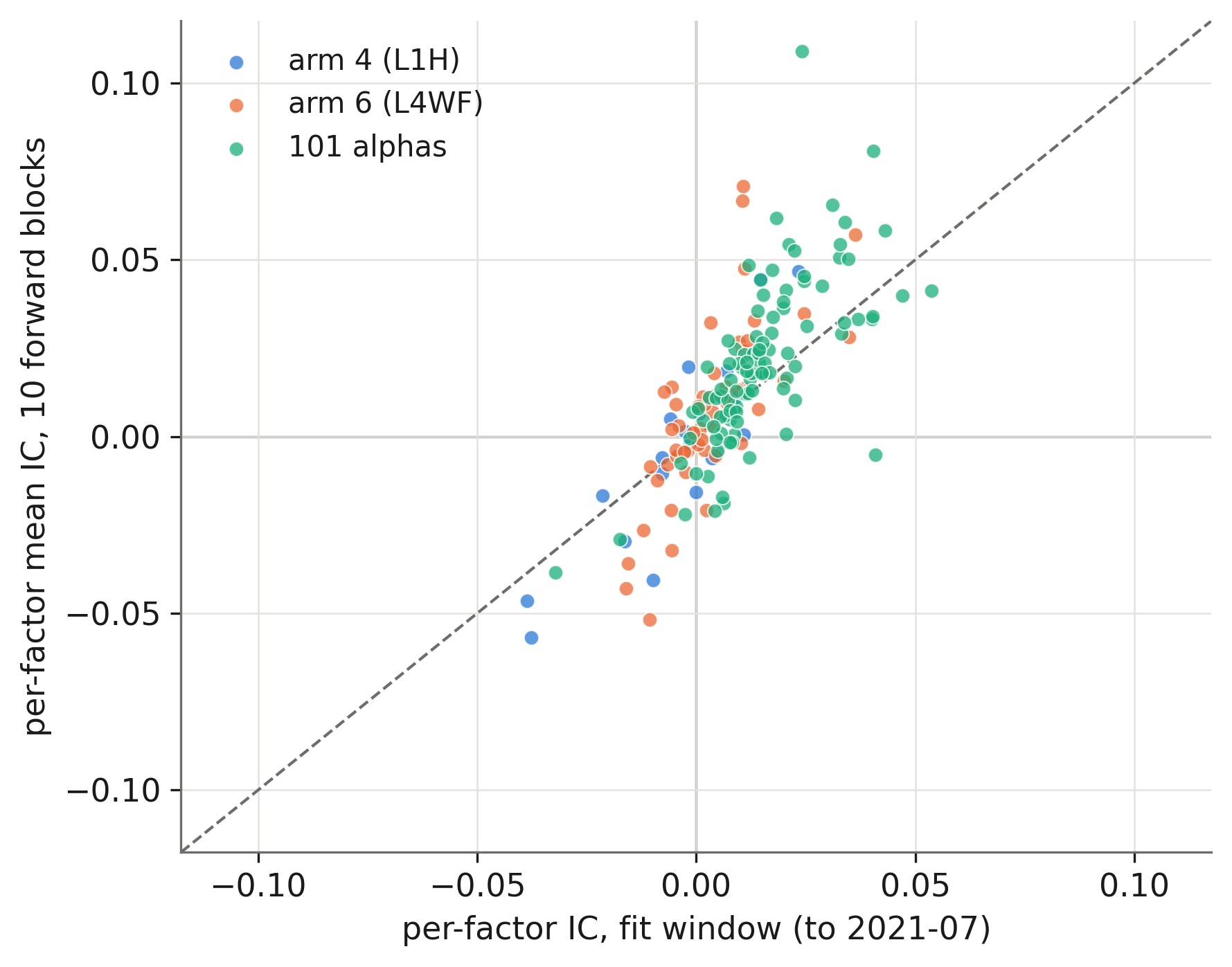}
        \caption{Per-alpha IC, fit window versus walk-forward}
    \end{subfigure}

    \vspace{0.4em}

    \begin{subfigure}{0.49\textwidth}
        \includegraphics[width=\textwidth]{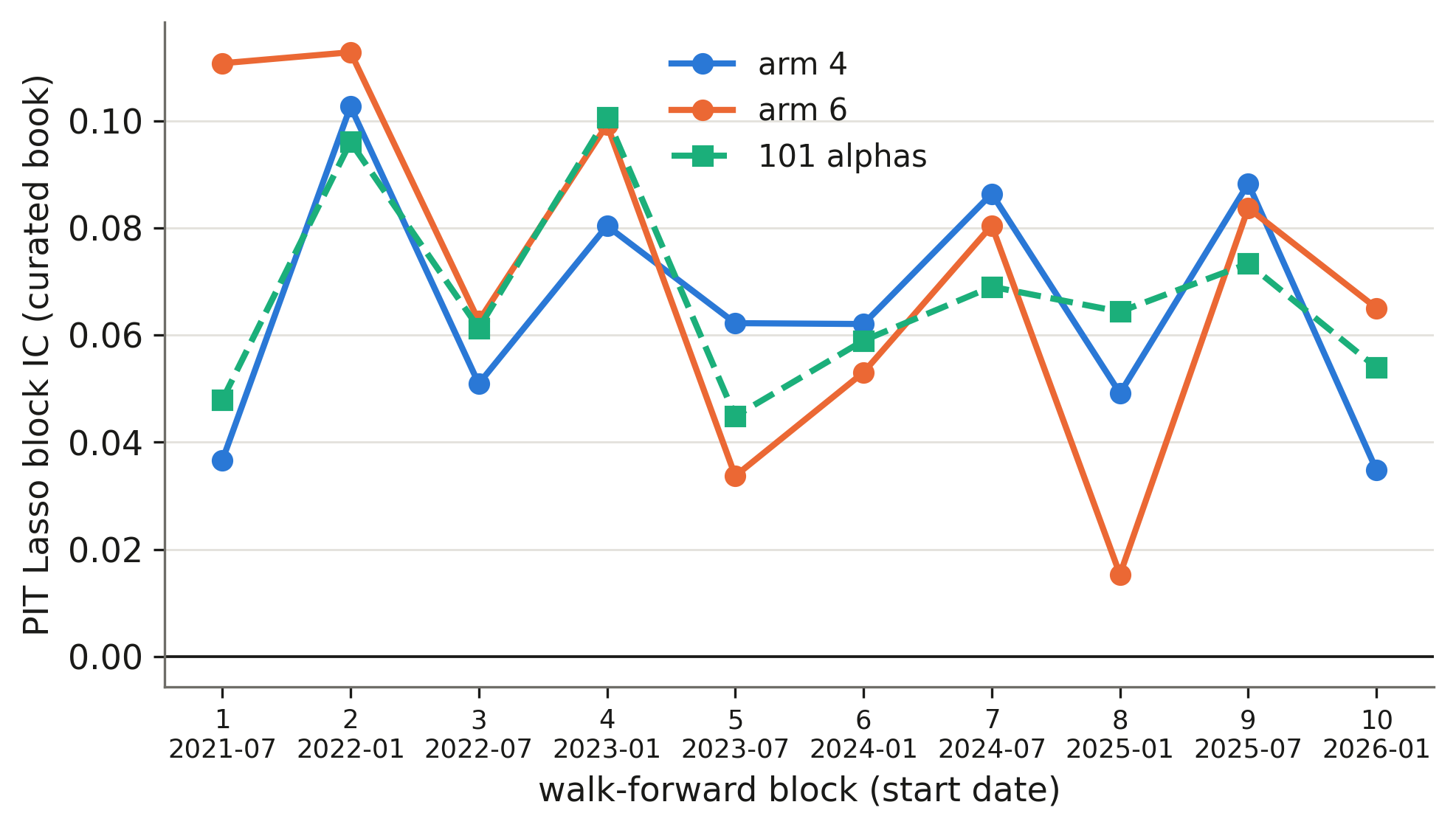}
        \caption{Walk-forward Lasso IC per block}
    \end{subfigure}\hfill
    \begin{subfigure}{0.49\textwidth}
        \includegraphics[width=\textwidth]{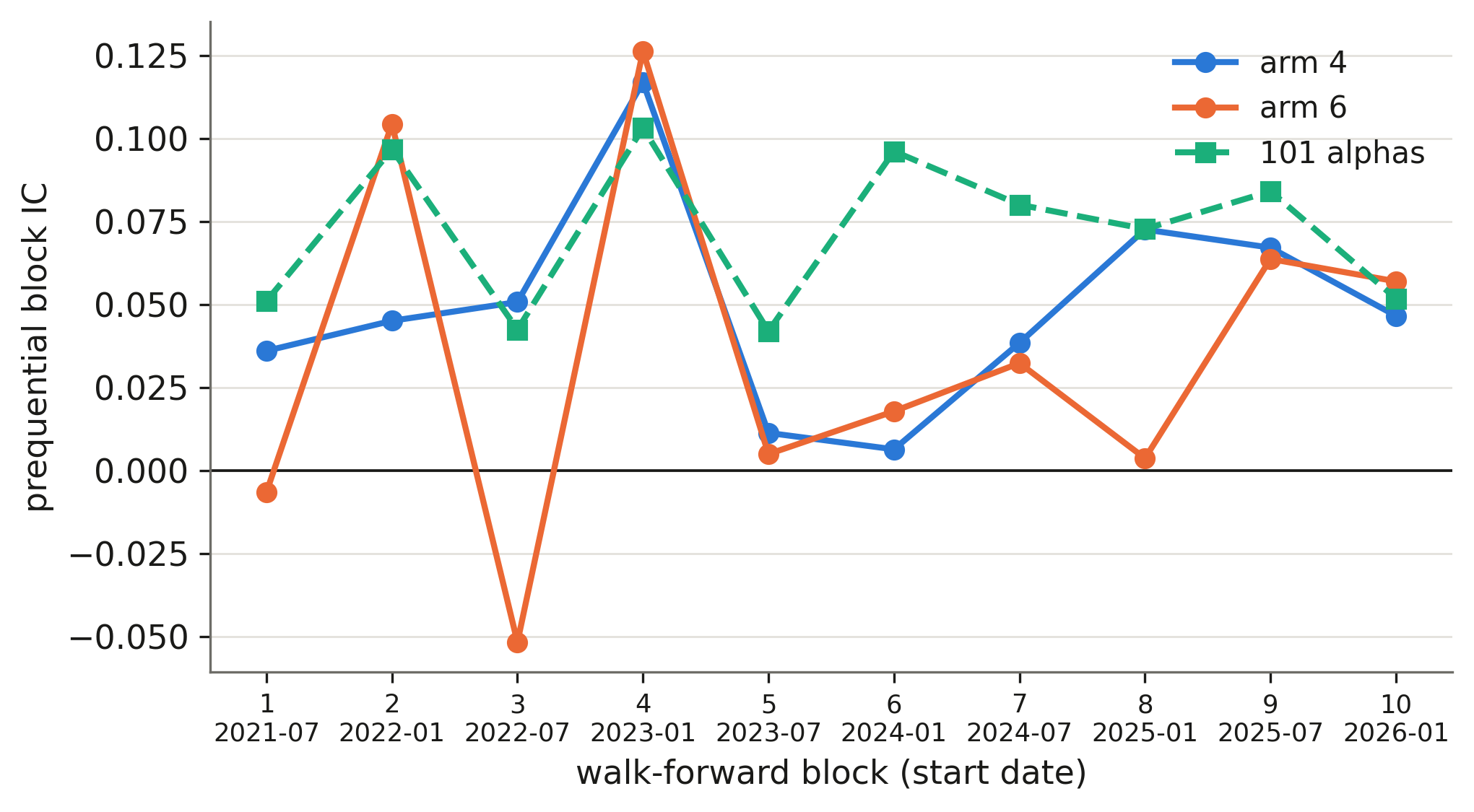}
        \caption{Prequential LightGBM IC per block}
    \end{subfigure}
\caption{Structure and stability of the selected collections and the
benchmark. Panel (a) shows the clustered correlation matrix of the union of
arm~4, arm~6 and the 101 alphas; the benchmark's diagonal block is visibly
dense while the system collections are sparse, and the system's few
correlated clusters align across arms and correlate with parts of the
benchmark block. Panel (b) plots each member's pooled IC on the fit window
(2010 to July 2021) against its mean block IC on the walk-forward span;
points on the diagonal retain their in-sample edge out of sample. Panels
(c) and (d) trace the two combined records across the ten walk-forward
blocks from July 2021 to July 2026, spanning the 2022 drawdown and the
subsequent recovery; each point is the pooled IC of the refitted combiner
on one 126-day block unseen at fit time.}
\label{fig:structure}
\end{figure}

\paragraph{The 101 formulaic alphas.} Under the Lasso combiner the three
collections are close, $0.067$ for the benchmark against $0.065$ and $0.072$ for
arms 4 and 6, and the comparison is conservative in our disfavour, since the
benchmark's published form carries no trial count and therefore no deflation
although it is the survivor of years of proprietary search and publication
filtering. The collections separate on structure. The benchmark wins
clearly on per-alpha quality, median absolute IC $0.021$ against $0.011$
with only 11\% of members flipping sign, and it is one of the two
collections in the table for which the nonlinear combiner beats the linear
one, at $0.072$. The price is redundancy. Its 101 members collapse to $7.6$
effective alphas, an effective-alpha share of $0.08$ against $0.55$ for
arm~4 and $0.39$ for arm~6, and its mean absolute pairwise correlation of $0.26$ is
roughly two and a half times ours; the dense diagonal block in
Figure~\ref{fig:structure}(a) is this redundancy made visible, and
interaction terms between collinear proxies of a strong latent signal are
exactly what a boosted combiner can exploit
\citep[\S8]{friedman2008predictive}. The scatter in
Figure~\ref{fig:structure}(b) shows both the benchmark's members and ours
retaining their fit-window ICs on the walk-forward span, direct evidence
that the protocol measures persistent structure, and
panels (c) and (d) of the same figure show every Lasso record positive in every block
across five years. The benchmark's stability is itself remarkable, since
published return predictors typically decay once they are known and traded,
and a decade of public availability has evidently not eroded this
collection; alphas that match such a durable reference out of sample are
measured against a high and stable bar, not a decaying one. The value
proposition of our system is therefore not
individual alphas stronger than the published benchmark, which it does not yet produce, but the other
half of the research problem. For about fifteen dollars and within hours it
produces, without a human in the loop, a collection of twenty-odd nearly
uncorrelated alphas, each traceable through the graph to the literature
that motivated it, that in combination predicts as well as a published
benchmark refined over a decade. Producing uncorrelated predictive content
is the hard part of alpha research, since a redundant alpha can be found
by perturbing a known one.

\paragraph{The genetic-programming baseline.} The GP miner's raw record,
$0.26$ under the Lasso combiner at zero LLM cost, is the strongest number in
Table~\ref{tab:results} and is wrong. Look-ahead in the programs is not the
cause; every member reproduces its signal exactly on a panel truncated in
2023, as the typed grammar contains no forward-looking operator. The
artefact sits in the evaluation metric. An alpha is assigned to the level
class when the lag-one autocorrelation of its signal, estimated per asset
and summarised by the median, lies above $0.9$; all fourteen of the GP
collection's published members qualify, at medians of $0.95$--$0.999$. For
such near-integrated series the within-block centring of the Pearson
correlation leaks the future, because the block mean subtracted at date $t$
contains the values after $t$. If the series rises after $t$, those future
values raise the block mean and push the centred value at $t$ down, so a
positive future increment is mechanically paired with a more negative
centred signal, and the effect accumulates over the block. A purely
synthetic random walk accordingly scores $-0.31$ against its own increments
under the metric, while an independent random walk scored against real
returns gives $-0.000$, so the artefact requires the self-reference between
signal and target; the sign is irrelevant to the search, since selection
acts on absolute IC. Under a causal variant that standardises with
expanding statistics and drops the centring, the collection's top alpha
collapses to $+0.002$. Restricted to the 57 level-clean pool members, the honest GP
record is a Lasso mean of $0.052$ with a per-alpha median of $0.006$ and
60\% of members flipping sign, at the bottom of the language-model band and
clearly below every grounded arm. The grounded collections contain no
comparable level-type member, and the reason lies in how candidates enter
the search. Every grounded candidate originates from an economic
hypothesis, and a bare transformation of the price level implements no
mechanism, so the class rarely enters the population, whereas the GP
baseline's candidates are random typed transformations of the raw fields,
level-type programs arise by construction, and once one enters, its
inflated block score dominates selection. The economic prior acts as a
safeguard the metric itself does not provide. The baseline's
role is the comparison it cleanly supports, that blind search over the same
data and evaluator does not find the economic structure grounded ideation
injects, and finds the evaluator's weakest point instead.

\subsection{Combining collections: how many effective alphas?}\label{sec:union}

The redundancy analysis invites two questions that go beyond any single
collection. What happens to the combined record when the researched
collections are pooled with each other and with the benchmark, and how many
genuinely distinct alphas do the resulting sets contain? The second
question is answered from two deliberately different angles. The
participation ratio of Equation~\eqref{eq:neff} counts directions in the
correlation structure of the signals, with no reference to returns. A
greedy forward selection under a static ordinary-least-squares combiner
asks instead how few alphas the combined forecast measurably needs:
alphas are added one at a time on the pre-2021 fit window, each step
picking the alpha that most improves the combined fit, and $k^{*}$ is the
smallest subset whose frozen combination reaches 95\% of the full
collection's walk-forward record. Table~\ref{tab:union} reports both views.

\begin{table}[t]
\centering
\small
\begin{tabular}{l cc ccc c cc}
\toprule
Collection & $\overline{\mathrm{IC}}_{\mathrm{Lasso}}$ &
$\mathrm{med}\,|\overline{\mathrm{IC}}|$ & $|\mathcal B|$ &
$\Neff/|\mathcal B|$ & $\Neff$ & $\overline{|\rho|}$ &
$\overline{\mathrm{IC}}_{\mathrm{greedy}}$ & $k^{*}$ \\
\midrule
101 alphas        & 0.0670 & 0.0207 & 101 & 0.08 & 7.6  & 0.26 & 0.0543 & 4 \\
arm 4             & 0.0653 & 0.0112 & 22  & 0.56 & 12.2 & 0.10 & 0.0697 & 2 \\
arm 6             & 0.0717 & 0.0114 & 57  & 0.39 & 22.0 & 0.09 & 0.0608 & 40 \\
arms 4 and 6      & 0.0674 & 0.0114 & 79  & 0.29 & 23.1 & 0.09 & 0.0568 & 1 \\
101 + arm 4       & 0.0664 & 0.0196 & 123 & 0.08 & 9.6  & 0.22 & 0.0543 & 4 \\
101 + arm 6       & 0.0686 & 0.0180 & 158 & 0.08 & 12.4 & 0.17 & 0.0431 & 3 \\
101 + arms 4, 6   & 0.0677 & 0.0179 & 180 & 0.07 & 13.3 & 0.17 & 0.0431 & 3 \\
\bottomrule
\end{tabular}
\caption{The benchmark, the collections of arms 4 and 6, and their unions,
scored under the identical walk-forward protocol. $k^{*}$ is the smallest
number of greedily selected alphas whose frozen combination reaches 95\%
of the full collection's walk-forward record, with selection performed on
the pre-2021 fit window only, and
$\overline{\mathrm{IC}}_{\mathrm{greedy}}$ is the mean block IC of that
$k^{*}$-alpha subset; both use a static ordinary-least-squares combiner
refit once on the fit window, so their level is not directly comparable to
the Lasso column, which refits every block.}
\label{tab:union}
\end{table}

The combined record answers the first question quickly. Under the Lasso all
seven sets sit within a narrow band between $0.065$ and $0.072$, so pooling
neither lifts nor damages the combined performance, and the best single
collection, arm 6, is not improved upon by any union. What pooling changes
is the structure, and here the two families behave differently. Pooling the
two researched collections yields the largest effective count of the table,
$23.1$ at a mean correlation of $0.09$, consistent with their
near-orthogonality in Figure~\ref{fig:structure}(a). Every union that
contains the benchmark, by contrast, collapses to an effective share of
$0.08$, however diverse the added collection is; the union of the benchmark
with arm 6 has $12.4$ effective alphas, fewer than arm 6 alone, although
it contains every member of arm 6. This is a property of Equation~\eqref{eq:neff}
rather than of the alphas. The ratio is a concentration measure of
the eigenvalue spectrum, the benchmark's dominant eigenvalues are far
larger than any eigenvalue of the researched collections, and they dominate
the squared sum in every set that contains them, so such a union adds
members much faster than directions.

The greedy view measures something different, and its subsets are small
almost everywhere. The benchmark's record is reproduced by four of its
members, arm 4's by two, and the union of the two researched collections
saturates after a single alpha, while arm 6 alone requires forty. Two
features warn against reading $k^{*}$ as dimensionality. It is unstable,
since collections of similar spectral diversity produce values of one, two
and forty, and the selection is noise-limited, since an alpha can span a
genuinely new direction and still add less measurable in-sample fit than
the selection threshold resolves. In particular $k^{*}$ need not exceed $\Neff$, since a collection can span
many directions of which few carry measurable forecast strength, and it
need not grow under pooling, since the 95\% threshold is relative to the
set's own full record, which a larger unregularised fit can lower. What the greedy view does measure is
where the individually strong material sits. In the benchmark-containing
unions the selection saturates at three to four members drawn from the
benchmark, restating the per-alpha finding of
Section~\ref{sec:benchmarks}: the individually strongest alphas are the
benchmark's, while the value of the researched collections lies in
directions individually too weak for a marginal-fit selector to justify,
yet visible to the correlation structure.

For a reader who wants the effective count as a concrete list rather than a
number, a subset of $\lceil\Neff\rceil$ named members is selected for every
set of Table~\ref{tab:union} by QR decomposition with column pivoting
\citep{businger1965linear,golub2013matrix} on the matrix of standardised
fit-window signals; the pivoting greedily selects, at each step, the member
least explained by those already chosen, reads no walk-forward outcome, and
is deterministic given the signals. The selected alpha programs are
published in the folder \texttt{effective\_factors} in the repository \citep{wuerker2026repo}. For the full union,
ten of the fourteen selected directions come from the researched
collections, seven from arm 6 and three from arm 4, although the benchmark
contributes more than half of the union's members.

\subsection{Temporal Contamination}\label{sec:contamination}

The one channel the harness cannot close is the research model's training
corpus, which contains most of the evaluation period
\citep{ye2026alpha,li2025profit}; the probe repeats grounded configurations
with GPT-4o-mini, whose cutoff of October 2023 covers at most four of the
ten blocks. The first attempt produced a record five times the stronger
model's, and inspection found literal look-ahead, an alpha shifting returns
backward by a negated variable that the constant-based static check missed;
the validator was extended, a dynamic causality gate now recomputes every
published alpha on a truncated panel, and no further violation exists in
any reported collection. The corrected rescore and the arm-3b run retain grounded-level records
($0.036$ and $0.049$ prequential) with no
degradation pattern at the cutoff boundary, so no relevant contamination is
detectable in the reported records, with the stated caveat that a two-model
probe bounds the channel rather than closing it. What the weaker model does
lose is structure, effective-alpha counts of $4.6$--$8.1$ against the
stronger model's $12$--$13$ at doubled mean correlations. Model quality
expresses itself less in the strength of surviving alphas than in the
diversity of the collection and the reliability of the code.

\section{Discussion and outlook}\label{sec:discussion}

The system was conceived around its evolutionary loop, in the tradition the
introduction describes, and the grounding layer was added to feed that loop
better raw material. The evidence inverts the hierarchy. Grounded ideation
alone reaches the quality of the full evolutionary system at a seventh to
an eighth of the cost and a tenth of the trial count, evolution pays only
where ideas are
ungrounded, and a debate adds no value. We read this as a statement
about where the binding constraint sits. Selection can only choose among the
ideas it is given, and once the ideas are well directed, additional search
mostly reshuffles them; the constraint is upstream, in ideation.

This reading is consistent with what is known about search under weak
verifiers. The discovery systems in which evolutionary loops demonstrably
create knowledge, FunSearch and AlphaEvolve among them, operate against
cheap, exact evaluators \citep{romera2024mathematical,novikov2025alphaevolve}.
A financial backtest is the opposite, noisy, slow and gameable, and our GP
baseline shows concretely what an optimiser does with a gameable evaluator.
Under such a verifier the return on search intensity is structurally low,
and the return on the quality of proposals is high, which is exactly the
pattern the ladder measures.

The outlook, then, is better ideation, and two directions follow directly
from the results. The first is cross-community synthesis. The mechanism
groups currently seed each community in isolation, and the one operator
that crosses communities runs at low probability inside the evolutionary
loop that adds little. Literature-based discovery suggests inverting this,
requiring hypotheses that connect two regions of the graph which no paper
joins, in the manner of Swanson's fish-oil--Raynaud hypothesis
\citep{swanson1986undiscovered}. That such combination is where current
models can create genuine novelty has a striking recent existence proof. An
unreleased research model autonomously found a proof raising the
unconditional lower bound on the proportion of simple critical-line zeros of
the Riemann zeta function from $5/12$ to $2/3$, formally verified in Lean
and externally reviewed, by combining a pair-correlation second-moment
result with a structural observation of Bombieri that the intervening
literature had never joined \citep{alpoge2026more}. The lesson transfers
with a caution attached. Evaluations of forced concept pairing show that
semantic distance alone does not produce useful ideas; expert ratings of
ideas generated from distant concept pairs are no better than
unconditioned generation \citep{gu2024interesting}, high-impact work
combines an atypical tail with a conventional core rather than maximal
atypicality \citep{uzzi2013atypical}, and LLM idea novelty shrinks under
execution \citep{si2026ideation}. A Swanson operator over our graph should
therefore sample mechanism pairs for coherence as well as distance, and be
judged by the walk-forward record of the alphas it yields, not by the
novelty of its prose.

The second direction is an empirical layer on the graph itself. The
correlation clusters of Figure~\ref{fig:structure}(a) show alphas with
different stated mechanisms and different constructions producing correlated
signals active in the same regimes, structure the mechanism level of the
graph cannot see. A layer recording the realised correlation and regime
behaviour of alphas from past runs, accumulated across runs, would let the
group construction pair literature regions by weakly correlated realised
behaviour rather than by narrative distance, and would let gap queries
distinguish unexploited mechanisms from unexploited behaviour. Whether the
diversity effect saturates in repeated operation, as surviving alphas close
gaps and steer subsequent runs elsewhere, is open; the ladder froze the
graph for comparability, and the evidence points both ways, since our
collections' clusters overlap parts of the benchmark while the accidental
breadth of the random-papers arm produced the most independent collection
of the ladder. The same experiment has a second axis, the size of the
corpus itself. Extraction and embedding cost fractions of a cent per paper,
so scaling the corpus to entire arXiv categories is cheap, and the finding
that grounding carries the value makes this the most promising lever to
pull; the random-papers arm tempers the expectation, since it shows that
breadth without evidence weighting does not help.

The limitations are stated plainly. All reported quantities are forecast
statistics at a six-day horizon on one hundred liquid names; no claim about
net returns after costs is made, and the step from forecast to portfolio is
outside this paper. The contamination channel is bounded by a two-model
probe, not closed. The transfer evidence rests on a survivorship-biased
universe. Single-run comparisons inherit block-level dispersion, and where
we call a difference a null, three-seed replication supports it, but wider
replication budgets would tighten the bands. The evaluation metric itself
has a documented weakness for near-integrated signals which the
language-model collections do not exploit but the GP baseline did, and collections from
the ungrounded arm ride partly on it.

The one-sentence summary is unchanged from the thesis this paper distils.
Language-model agents become useful alpha researchers when a map of the
literature tells them where to look and a deterministic harness decides what
survives; the collections they then produce rival a decade-old published benchmark
in combination while clearly exceeding it in diversity, and the path forward
runs through better ideas, in particular through principled combination of
literatures, not through more search.

\section*{Reproducibility and provenance}

The framework, the frozen knowledge-graph snapshot, the effective-alpha
lists and the run configurations are public at
\url{https://github.com/lucawuerker/alpha-factor-agents} (v0.1.0)
\citep{wuerker2026repo}. The repository contains no redistributable vendor
market data; runs reconstruct panels from the user's own data source. This paper is a condensed version of the author's MSc thesis at the
Department of Mathematics, Imperial College London (2026). The thesis
contains the complete specification of the framework, the full forensic
analyses summarised here, and the appendices with all prompt templates and
proofs; its full text is included in the repository.

\section*{Acknowledgements}

This work grew out of the author's MSc thesis at Imperial College London,
and it owes much to Dr.~Tom Hadfield, who supervised that thesis. His
guidance, his time, and his
careful feedback shaped this work throughout.

\bibliographystyle{plainnat}
\setlength{\bibsep}{1pt}
{\footnotesize
\bibliography{biblio}
}

\end{document}